\documentclass[10pt,twocolumn,letterpaper]{article}
\usepackage[pagenumbers]{cvpr}

\usepackage{amsmath,amssymb,amsthm}
\usepackage{booktabs}
\usepackage{graphicx}
\usepackage{xcolor}
\usepackage{microtype}
\usepackage{enumitem}
\definecolor{cvprblue}{rgb}{0.21,0.49,0.74}
\usepackage[breaklinks,colorlinks,allcolors=cvprblue]{hyperref}
\usepackage[capitalize]{cleveref}

\theoremstyle{plain}
\newtheorem{proposition}{Proposition}
\theoremstyle{definition}
\newtheorem{definition}{Definition}
\newtheorem{remark}{Remark}
\crefname{proposition}{Prop.}{Props.}
\crefname{remark}{Remark}{Remarks}
\newcounter{wiwalg}
\crefname{wiwalg}{Alg.}{Algs.}
\Crefname{wiwalg}{Algorithm}{Algorithms}

\makeatletter
\renewcommand\paragraph{\@startsection{paragraph}{4}{\z@}{1.6ex \@plus 0.6ex \@minus .2ex}{-1em}{\normalfont\normalsize\bfseries}}
\makeatother

\newcommand{\stackhead}[1]{\begin{tabular}[b]{@{}c@{}}#1\end{tabular}}

\newcommand{\R}{\mathbb{R}}
\newcommand{\spn}{\operatorname{span}}
\newcommand{\dist}{\operatorname{dist}}

\title{What-If Weights: Adapting a Frozen World Model\\to Physical Faults with a Few Dials}

\author{Mohammed Ishaq Ansari \qquad Naveed Akhtar\\
The University of Melbourne, Australia}

\begin{document}
\maketitle

\begin{abstract}
World models let a robot plan by predicting the outcomes of its commands before executing them.
Once trained, however, a world model is frozen at the physics of its training data, while the physics of a deployed robot can change at any time.
For instance, when a motor starts responding more strongly than before, the model's predictions err in the same direction at every step, and the planner fails on attempt after attempt.
Existing remedies either relearn many parameters from the few transitions observed on the robot, which is slow, or must be built into training, which excludes models that are already trained.
We present What-If Weights, which prepares a frozen world model for potential faults before deployment and adapts it on the robot without fine-tuning.
Our method requires no data from the faulty world, and leverages a basic simulator in which a fault can be switched on.
We efficiently pre-tune a copy of the model on episodes replayed in that simulator and record its difference from the original weights as a `what-if' package.
On the robot, a what-if  package gets scaled by a dial and added to the frozen weights, and the dials are re-estimated after every step from the gap between predicted and observed outcomes.
This estimate needs to be made only in the few coordinates the planner scores. In these coordinates, the packages shift the predictions along only two or three directions.
Adapting a model with 14 million weights thus reduces to inferring a few dials, resolving a key adaptation bottleneck.
On five settings of our first benchmark, three dials raise success from at most 2.8\% to 60.0--80.0\% by the tenth attempt, whereas online fine-tuning on the same transitions remains  at 3.3--56.7\% by then.
On a second benchmark, applied post hoc to a model released by others, two dials outperform the best of the published online adaptation methods we reran on all five faults, by up to 22.4 points.
\end{abstract}

\section{Introduction}
\label{sec:intro}

\begin{figure*}[t]
  \centering
  \includegraphics[width=\textwidth,height=2.25in,keepaspectratio]{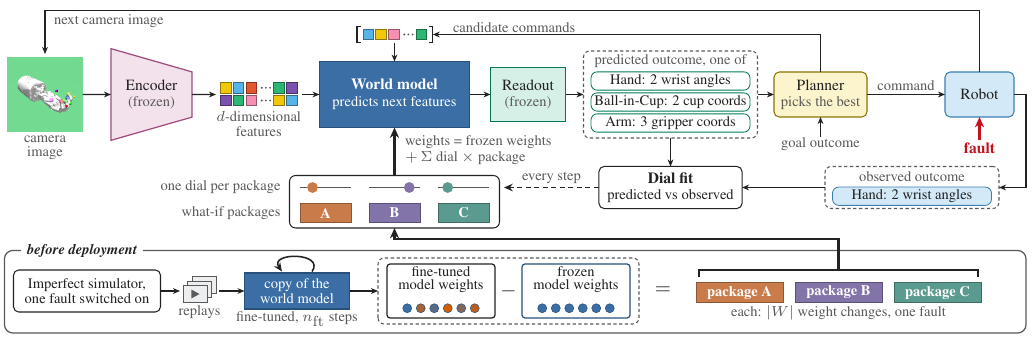}
  \caption{\textbf{Adapting a frozen world model becomes inference over a few dials.}
  \emph{Top:} from encoded camera images, the frozen world model predicts the outcome of each candidate command in the coordinates the task scores, e.g., two wrist angles of a robot hand, and the planner executes the best command.
  A fault (red) changes how the robot responds, so these predictions go wrong.
  \emph{Bottom:} before deployment, we fine-tune a copy of the world model in an imperfect simulator with one fault switched on; its weights minus the frozen weights form a what-if package, one per anticipated fault.
  \emph{Middle:} on the robot, each package is scaled by its dial and added to the frozen weights, and after every step the dial fit re-estimates the dials from the gap between the predicted and the observed outcome.}
  \label{fig:method}
\end{figure*}

A world model predicts how the world responds to a command, so a robot can compare commands in imagination before executing one~\cite{ha2018world,hafner2019planet}.
Recent models, e.g., joint-embedding predictive architectures (JEPAs),  predict features and plan by searching over commands~\cite{assran2023ijepa,zhou2024dinowm,balestriero2026cwm}.
Once trained, such a model is frozen at the physics of its training data. However,   the physics of a deployed robot can change at any time. This mismatch can lead to  catastrophic planning failures.
For instance, consider a robot hand whose wrist motor suddenly responds more strongly than when the data were recorded.
The model still predicts the old response and now errs in the same direction on every transition, so the planner overshoots on every attempt and fails for the whole run.
We call this a \emph{proportional fault}, because the extra push grows with the command; a \emph{constant fault} adds the same push to every command.
On the Counterfactual World Models benchmark~\cite{balestriero2026cwm}, a lasting proportional fault leaves the benchmark's trained predictor (the base model) with as low as only 2.7\% planning success  (\cref{sec:results}).

Must the model relearn its physics from the failures that follow, or can it be prepared before the change happens?
Existing works handling such failures have  limitations.
Test-time adaptation relearns on the robot by gradient steps on its transitions~\cite{wang2026adajepa,soni2026sandwich,zhang2026jepattt,mete2026optta}, estimating many parameters from a few of them.
Recovery is therefore slow.
Models conditioned on physical parameters switch quickly~\cite{yu2017preparing,kumar2021rma,roder2025dali}, however the conditioning must be built into their training, so it cannot help a model that is already trained.
The correction rule of residual reuse~\cite{balestriero2026cwm} needs no training because it re-adds the last prediction error to every new prediction.
However, it fails when a disturbance scales the command, as here.

We show that the model can be prepared in weight space, and then adapted on the robot without retraining.
The preparation needs no data from the faulty world, only a rough simulator in which an anticipated fault can be switched on.
For a fault, we fine-tune a copy of the predictor on recorded episodes replayed in that simulator and record  the weight difference, a \emph{what-if package}.
At deployment the weights are the frozen base weights plus the packages, each scaled by its \emph{dial} (\cref{fig:method}).
After every transition, the \emph{dial fit} re-estimates the dials as their most probable values given the transitions seen (a maximum a posteriori fit) in the few coordinates the planner scores.
Adapting the model thus becomes inference over two to five numbers instead of optimisation over millions of weights.
The packages are prepared once and attached to a model that is already trained, with no change to its architecture or its training.
A library of packages thus acts as a set of prepared responses that a world model carries into deployment.

Why can a few dials serve a model with  millions of weights? The key reason is that the planner scores only a few coordinates.
Distinct faults lead to packages that look unrelated as weights (pairwise cosines 0.12 to 0.25); however, compared by their effect on the planner's coordinates, nine packages can hold up to 90\% of their energy in just two directions (\cref{sec:measure}).
Our main contributions are summarized as follows.
\begin{itemize}[leftmargin=*,itemsep=0pt,topsep=2pt]
\item \textbf{Method.} We propose What-If Weights, a method that adapts a frozen world model post hoc, without fine-tuning it on the robot, by inference over a small number (2--5) of dials on simulator-built packages (\cref{sec:method}).
\item \textbf{Evidence on two public benchmarks.} On five settings of the first, success under a lasting fault rises from 0.0 to 2.8\% for the base model to 57.7 to 78.7\% over the whole run, a level reached within five to ten attempts.
This is considerably better than online fine-tuning on each of fifteen trained models (\cref{sec:experiments}).
On the second, applied to a model released by others, it is above the best of the published online adaptation methods we reran on all five faults, by 7.6 to 22.4 points (\cref{sec:maze}).
\item \textbf{Dials that follow and report.} After a fault reverses, success is 70.3\% against 6.0\% for online fine-tuning.
A fault type without a package is not helped (2.7\%), but it is flagged in 100\% of attempts (\cref{sec:changes}).
\item \textbf{An account of how many dials are needed.} A two-sided bound links the count of directions to prediction error on recorded transitions, a measurement gives two to three directions, and planning tests mark where it stops.
Single-fault packages cover combined faults on the second benchmark, only partly on the first (\cref{sec:count,sec:maze}).
\end{itemize}

\section{Problem setting}
\label{sec:setting}
The described setting holds for any world model that predicts in a feature space, planner and fault family.  \cref{sec:setup} instantiates them with the setup used in this work for a concrete discussion.

\paragraph{Planning with a latent world model.}
A frozen encoder maps an observation $o_t$, e.g., a camera image, to a feature $z_t\in\R^d$.
A predictor $f_W$ with weights $W$ predicts the next feature from $z_t$ and a command $a_t$.
The trained predictor, frozen at $W_0$, is the \emph{base model}.
Because a task is usually scored in a few quantities, a frozen readout $h:\R^d\to\R^m$ returns these $m$ coordinates, e.g., two wrist angles on a robot hand.
A sampling-based planner, e.g., the cross-entropy method~\cite{rubinstein1999cem}, executes the best of many sampled commands.
It scores a candidate $a$ by how far one predicted step lands from the goal $y^\star$,
\begin{equation}
  J(a) = \big\| S^{-1}\big(h(f_W(z_t,a)) - y^\star\big)\big\|^2 ,
  \label{eq:cost}
\end{equation}
where the diagonal matrix $S$ holds the spread of each coordinate, so that all coordinates count equally.
The planner thus only ever looks at these $m$ numbers, so errors elsewhere in the predicted feature do not affect its choice.
An attempt, i.e., one episode of planning towards a goal, succeeds if the root-mean-square scaled distance of the robot's final coordinates to its goal is below a threshold $\kappa$.

\paragraph{Faults.}
A fault $\theta$ changes how the robot responds to a command, and it is \emph{lasting} if it persists over many attempts.
For instance, a proportional fault adds a push that grows with the command, a constant fault adds the same push to every command, and a combined fault mixes the two.
The family $\Theta$ holds the faults anticipated before deployment, of any size, e.g., constant and proportional faults of either sign; packages are built for a few representative members.
A lasting fault is especially damaging to a frozen model.
Disturbances that vary from step to step, where the training data contain them, average out in the model's prediction, whereas a lasting fault shifts every outcome the same way.
The predictions thus err in the same direction on every transition, and the planner repeats the same mistake, e.g., overshooting the goal, on every attempt.

\paragraph{Goal and assumptions.}
During deployment the robot meets an unknown lasting fault $\theta$, and relearning the base model's many weights from few transitions is slow.
Our goal is therefore to recover planning under $\theta$ without retraining, within a few attempts, from only the transitions $(z_s,a_s,z_{s+1})$ observed so far.
Before deployment, we assume access to the trained model, its training episodes or other recorded episodes, and a rough simulator in which an anticipated fault can be switched on.
We need neither data from the faulty world nor changes to the model's training, so the method applies to already trained models, including ones released by others.
On the robot, every method sees only encoded observations and commands.

\section{Method}
\label{sec:method}
What-If Weights rests on a simple observation: fine-tuning a copy of the base model in a simulated world with one fault moves its weights in a particular direction.
We keep this weight difference as a reusable \emph{what-if package}, which is prepared once, offline, and can be attached to an already trained model.
On the robot, we therefore relearn nothing and only decide how much of each package applies, which is one number per package, its \emph{dial}.
Suppose a motor starts responding more strongly than before.
Then the package for that fault, with its dial near one, makes the model predict the stronger response, whereas a dial near zero leaves the model unchanged.
\Cref{fig:method} illustrates the idea, and \cref{alg:method} lists the procedure.

\begin{figure}[t]
  \small
  \hrule height 0.8pt\vspace{3pt}
  \noindent\refstepcounter{wiwalg}\label{alg:method}\textbf{Algorithm~\thewiwalg}\enspace What-If Weights\par
  \vspace{3pt}\hrule\vspace{3pt}
  \noindent\textit{Before deployment (once per anticipated fault $\theta\in\Theta$)}
  \begin{enumerate}[label=\arabic*:,leftmargin=1.8em,itemsep=0pt,topsep=1pt,parsep=0pt]
    \item Replay recorded episodes in the simulator with $\theta$ on at level $g_{\mathrm{b}}$; encode the frames
    \item Fine-tune a copy of the predictor from $W_0$ for $n_{\mathrm{ft}}$ steps on the replay targets, giving $W$
    \item Add the package $D\leftarrow W-W_0$ to the library
    \item Once for the library: build $D_0$; calibrate $\Sigma$, $\tau$ on simulator replays
  \end{enumerate}
  \noindent\textit{On the robot (after every transition $(z_s,a_s,z_{s+1})$)}
  \begin{enumerate}[resume*]
    \item \textbf{if} first transition of an attempt \textbf{and} the change test favours a change \textbf{then} $\mathcal M\leftarrow\emptyset$ \hfill(optional)
    \item $\mathcal M\leftarrow\mathcal M\cup\{(z_s,a_s,z_{s+1})\}$
    \item $\hat c\leftarrow$ minimiser of \cref{eq:map}, started from the previous $\hat c$
    \item \textbf{if} the out-of-library flag fires \textbf{then} report it; $\hat c\leftarrow 0$ for the rest of the attempt \hfill(optional)
    \item Plan the next command by minimising $J$ in \cref{eq:cost} with weights $W(\hat c)$
  \end{enumerate}
  \vspace{2pt}\hrule height 0.8pt
\end{figure}

\subsection{Building packages before deployment}
\label{sec:packages}
To build the package of a fault $\theta\in\Theta$, we replay the commands of the recorded training episodes in the simulator with $\theta$ switched on at a build level $g_{\mathrm{b}}$, and encode the rendered frames.
We then fine-tune a copy of the predictor from $W_0$ for $n_{\mathrm{ft}}$ steps on targets made from these replays, and keep $D=W-W_0$.
A rough simulator suffices, because a package only has to point the model in the right direction, while the amount of change is inferred on the robot by the dial.
For the same reason, $g_{\mathrm{b}}$ need not equal the size of the fault met on the robot.
Each sign of a fault, e.g., a motor responding more strongly or more weakly, gets its own package, because a fault and its opposite do not change the model in exactly opposite ways (\cref{sec:measure}).

The fine-tuning targets follow one of two recipes.
A package \emph{trained directly} targets the simulator's replayed features.
A package \emph{trained on the change} instead targets the recorded next feature plus the difference between two simulator replays of the same commands, one under the target condition and one under the conditions of the recording.
The part of the simulator's error shared by the two replays cancels in this difference, while the recorded feature anchors the target in real data.
\Cref{sec:components,sec:maze} compare the two recipes.

When the training data carry random disturbances, a \emph{no-fault package} $D_0$ is useful as well, because the base model then predicts their average outcome, whereas a deployed robot is in one fixed condition.
It is trained on the change, with a disturbance-free world as the target condition.
The \emph{library}, a set of prepared responses, holds the $K$ packages whose dials are fitted on the robot, typically $D_0$ and the packages of the anticipated faults.

\subsection{The adjusted model and its dials}
\label{sec:estimator}
On the robot, the predictor uses the base weights plus each package scaled by its dial,
\begin{equation}
  W(c) = W_0 + \textstyle\sum_{i=0}^{K-1} c_i D_i, \qquad c\in\R^K .
  \label{eq:wc}
\end{equation}
The dials act on the weights rather than on the command, so they can express faults that are not a re-mapping of the command, e.g., a changed mass.
Setting $c=0$ recovers the base model, and setting dial $i$ to one and the others to zero gives the copy fine-tuned for package $i$.

After each transition $(z_s,a_s,z_{s+1})$, the \emph{dial fit} re-estimates the dials from the transitions stored in a memory $\mathcal M$, as is common in state estimation~\cite{rao2003mhe}.
It chooses the dials that best explain what the robot has seen, while staying near the base model unless the data say otherwise:
\begin{gather}
  \hat c = \arg\min_{c}\; \frac{1}{2\tau}\sum_{s\in\mathcal M} \|r_s(c)\|^2_{\Sigma^{-1}} + \frac{\beta}{2}\|c\|^2, \label{eq:map}\\
  r_s(c) = h\big(f_{W(c)}(z_s,a_s)\big) - h(z_{s+1}), \nonumber
\end{gather}
with $\|r\|^2_{\Sigma^{-1}}=r^{\top}\Sigma^{-1}r$.
The readout residual $r_s(c)$ is the gap between the predicted and the observed outcome of transition $s$.
The first term sums the squared gaps, with each coordinate scaled by the expected noise $\Sigma$ and a temperature $\tau$ setting how strongly the data count.
The second term is a prior centred on the base model, whose strength $\beta$ keeps a few noisy transitions from pulling the dials far from zero.

The fit compares readouts, not features, because the planner judges a command only through the $m$ readout coordinates in \cref{eq:cost}.
A fit on all $d$ feature coordinates, most of which the readout ignores, would spend the few dials on explaining changes that the planner never scores.
This mismatch between model fit and control objective is known in model-based control~\cite{lambert2020objective,mete2026optta} and in edited JEPA world models~\cite{kocabay2026wsp}.
A feature-space fit lowers success in all our experiments (\cref{sec:components}).
The noise scale $\Sigma=v\,S^2$, i.e., the squared coordinate spreads scaled by a factor $v$, and the temperature $\tau$ are both calibrated from replays in the same rough simulator (\cref{app:details}).
With only $K$ unknowns, a few steps of a standard least-squares solver, started from the previous estimate, suffice after each transition.

\subsection{Following a changing fault and reporting an unknown one}
\label{sec:gate}
The memory keeps every transition across attempts, so that evidence about a lasting fault accumulates from one attempt to the next.
However, the carried estimate becomes wrong once the fault changes, e.g., when the motor's extra response reverses.
At the first transition of each attempt, the \emph{change test} therefore compares how well the carried estimate and a fresh start from the base model explain that transition, as in Bayesian change-point detection~\cite{adams2007bocpd}.
The test assigns a prior probability $\pi$ to a change and, if a change is more likely than not, empties the memory.

A fault may also lie outside the library, e.g., a fault type without a package, so that even the best dials leave a large gap between predicted and observed readouts.
The \emph{out-of-library flag} fires when the attempt's mean squared gap at the fitted dials, scaled by the expected noise, exceeds the $q$-th percentile seen on fault-free simulator replays.
The method then reports the fault and plans the rest of the attempt with the base model, all dials at zero, rather than trust dials that do not explain the data.
Both safeguards are optional: the main results (\cref{sec:results}) use neither, and \cref{sec:changes} turns them on.

\section{How many packages? The readout-space view}
\label{sec:count}

\begin{figure*}[t]
  \centering
  \includegraphics[width=\textwidth,height=1.55in,keepaspectratio]{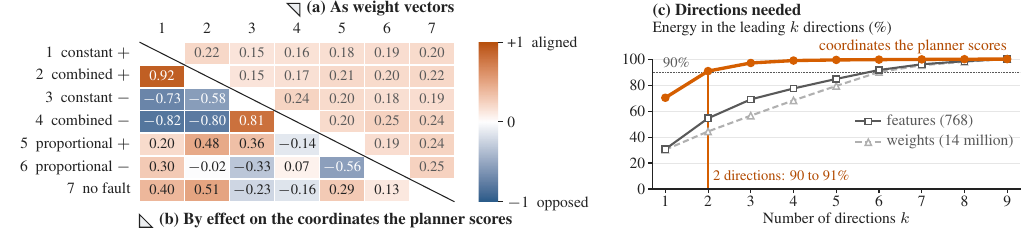}
  \caption{\textbf{Packages that look unrelated as weights are few directions in the coordinates the planner scores.}
  Cosines between seven packages on the hand's combined-fault setting, one trained model.
  (a)~Upper triangle: as weight vectors, all pairs lie between 0.15 and 0.25, opposite faults included.
  (b)~Lower triangle: by their effect on the planner's scaled readout over 2,000 recorded fault-free transitions.
  Opposite faults are anti-aligned ($-0.73$ constant, $-0.56$ proportional, $-0.80$ combined).
  Constant and proportional of one sign are nearly independent (0.20, $-0.33$).
  The combined package aligns with constant (0.92, 0.81).
  (c)~Energy in the leading $k$ directions of nine packages (these and two combined-fault packages trained on the change; means over the trained models).
  Two directions hold 90 to 91\% of the readout effects.
  Weights and features need six or more for 90\%.}
  \label{fig:geometry}
\end{figure*}

Each package is as large as the predictor, which has millions of weights.
Why, then, should a few dials suffice, and how many packages does a fault family need?
The planner never looks at the weights, only at the $m$ readout coordinates of \cref{eq:cost}.
Packages that differ greatly as weights can move these $m$ numbers in nearly the same or nearly opposite directions.
We therefore count the distinct directions in which packages move these numbers (\cref{fig:geometry} previews the measurement of \cref{sec:measure}), and present a simple guarantee, a measurement and what they mean for planning.
In practice we use one package per fault type and sign plus the no-fault package; the analysis explains why so few suffice for prediction, and \cref{sec:basis} tests how far this carries to planning.

\subsection{A guarantee in readout coordinates}
\label{sec:bound}
We compare packages on a probe set $X=\{x_n=(z_n,a_n)\}_{n=1}^N$ of recorded features and commands, with packages $i=0,\dots,K-1$ as in \cref{eq:wc}.

\begin{definition}[Effects, cross-talk, error]
The readout effect of weights $W$ is the change of the planner's scaled coordinates relative to the base model,
\begin{equation}
  e(W)=\Big(S^{-1}\big[h(f_W(x_n))-h(f_{W_0}(x_n))\big]\Big)_{n=1}^{N}\in\R^{Nm}.
  \label{eq:effect}
\end{equation}
Package $i$ has effect $e_i=e(W_0+D_i)$.
The cross-talk at dials $c$ is what the sum of their effects misses,
\begin{equation}
  R(c)=e\big(W(c)\big)-\textstyle\sum_i c_i e_i .
  \label{eq:crosstalk}
\end{equation}
For a fault $\theta$, let $y_\theta(x)\in\R^m$ be a target readout at $x$, such as the readout of the next feature observed under $\theta$.
Its target effect is $t_\theta=\big(S^{-1}[y_\theta(x_n)-h(f_{W_0}(x_n))]\big)_n$.
The readout-prediction error of $W$ under $\theta$ on $X$ is, with Euclidean norms throughout,
\begin{equation}
  E_\theta(W)=\Big\|\Big(S^{-1}\big[h(f_W(x_n))-y_\theta(x_n)\big]\Big)_n\Big\| = \big\|e(W)-t_\theta\big\| .
  \label{eq:error}
\end{equation}
\end{definition}

For a smooth model and bounded dials the cross-talk is of second order in the package size, i.e., it shrinks quadratically as the packages shrink (\cref{app:proof}).
In words, a library can only do what its effects add up to.
If a fault's effect is close to a mix of the packages' effects and cross-talk is small, some dial setting predicts the faulty world well; if no mix comes close, none does.

\begin{proposition}[Reach of a library]
\label{prop:reach}
Let $c^\star\in\R^K$ satisfy $\|\sum_i c^\star_i e_i-t_\theta\|\le\delta$ and $\|R(c^\star)\|\le\varepsilon$.
Then $E_\theta(W(c^\star))\le\delta+\varepsilon$.
In particular, for a least-squares dial vector $c^\star\in\arg\min_c\|\sum_i c_i e_i-t_\theta\|$,
$\inf_c E_\theta(W(c))\le\dist\big(t_\theta,\spn\{e_i\}\big)+\|R(c^\star)\|$.
Conversely, $E_\theta(W(c))\ge\dist\big(t_\theta,\spn\{e_i\}\big)-\|R(c)\|$ for every $c\in\R^K$.
\end{proposition}
The proof is in \cref{app:proof}.

\begin{remark}[What the bounds count]
\label{rem:count}
Both bounds see the packages only through their effects and cross-talk, not through their angles as weight vectors.
Where cross-talk is small, they pin the best achievable error to the distance from the target effect to the span of the effects.
Over a fault family, no library of $K$ packages makes the worst case of this distance smaller than the best $K$-dimensional subspace does~\cite{pinkus1985nwidths} (\cref{app:proof}).
Hence the number of packages needed for prediction is governed by how many directions the fault family occupies in readout coordinates, not by the number of weights.
The targets of real faults are not available offline, so we measure the packages' own effects by $\eta_k$, the share of their total squared norm, or energy, captured by their $k$ leading directions (\cref{app:ident}).
The guarantee concerns prediction on recorded transitions; \cref{sec:basis} examines planning.
\end{remark}

\begin{table}[t]
  \centering
  \footnotesize
  \setlength{\tabcolsep}{3.4pt}
  \begin{tabular}{@{}lccccccc@{}}
    \toprule
     & \multicolumn{4}{c}{Lasting fault} & \multicolumn{3}{c}{No fault} \\
    \cmidrule(lr){2-5}\cmidrule(l){6-8}
    Robot, fault & Base & Reuse & \stackhead{Fine-\\tuning} & Ours & Base & \stackhead{Fine-\\tuning} & Ours \\
    \midrule
    \multicolumn{8}{@{}l}{Hand} \\
    \quad proportional & 2.7 & 1.2  & 21.2 & \textbf{78.3} & 25.3 & 45.0 & \textbf{49.3} \\
    \quad constant     & 0.3 & 9.5  & 37.0 & \textbf{69.8} & 20.0 & 44.0 & \textbf{62.3} \\
    \quad combined     & 2.8 & 11.2 & 39.2 & \textbf{77.3} & 25.0 & 37.3 & \textbf{68.0} \\
    \multicolumn{8}{@{}l}{Ball-in-Cup} \\
    \quad proportional & 2.2 & 1.5  & 30.8 & \textbf{57.7} & 32.0 & 42.7 & \textbf{60.0} \\
    \multicolumn{8}{@{}l}{Arm} \\
    \quad constant     & 0.0 & 37.2 & 67.8 & \textbf{78.7}$^{\ast}$ & 49.0 & 80.7 & \textbf{91.7} \\
    \bottomrule
  \end{tabular}
  \caption{\textbf{Three dials recover planning under lasting faults on every setting.}
  Success (\%) of the base model (Base), residual reuse (Reuse), tuned online fine-tuning (Fine-tuning) and What-If Weights (Ours).
  Entries pool three trained models and, under a fault, both fault signs.
  Bold marks the best method in each row, separately with and without a fault.
  Without a fault, our gain comes from the no-fault package, not from adaptation.
  $^{\ast}$With fault packages trained on the change instead of directly, 89.5\%.}
  \label{tab:main}
\end{table}

\begin{table}[t]
  \centering
  \footnotesize
  \setlength{\tabcolsep}{4.0pt}
  \begin{tabular}{@{}lccc@{}}
    \toprule
    Test on the hand & Ours & \stackhead{Fine-\\tuning} & Base \\
    \midrule
    \multicolumn{4}{@{}l}{\emph{Proportional fault that changes at attempt 50}} \\
    \quad Fault reverses sign & \textbf{70.3} & 6.0 & 2.3 \\
    \quad Fault is cleared & \textbf{47.3} & 23.7 & 24.7 \\
    \midrule
    \multicolumn{4}{@{}l}{\emph{Proportional fault, library too wide or too narrow}} \\
    \quad Two spare packages (five dials) & \textbf{78.2} & 21.2 & 2.7 \\
    \quad No package of the fault's type & 2.7$^{\dagger}$ & \textbf{21.2} & 2.7 \\
    \midrule
    \multicolumn{4}{@{}l}{\emph{Combined fault}} \\
    \quad Packages built on the combined fault & \textbf{77.3} & 39.2 & 2.8 \\
    \quad Single-fault packages only & \textbf{47.5} & 39.2 & 2.8 \\
    \qquad with best-fit dials held fixed & 36.8 & \textbf{39.2} & 2.8 \\
    \qquad as three leading readout directions & \textbf{41.8} & 39.2 & 2.8 \\
    \bottomrule
  \end{tabular}
  \caption{\textbf{The dials follow a changing fault, ignore spare packages and flag a missing one.}
  Success (\%) over three models and both fault signs; the first two rows count the attempts after the change.
  $^{\dagger}$Flag not acting; when on, it fires in 100\% of these attempts (\cref{app:details}).}
  \label{tab:changes}
\end{table}

\section{Experiments}
\label{sec:experiments}

\subsection{Benchmarks and implementation}
\label{sec:setup}
\paragraph{First benchmark and base model.}
Counterfactual World Models~\cite{balestriero2026cwm} records 8,192 episodes per environment, among them HandReach and FetchReach~\cite{plappert2018multigoal}, which we call the hand and the arm, and Ball-in-Cup~\cite{tassa2018dmc}.
The benchmark's own simulator plays the role of the robot, and our rough simulator is a deliberately degraded copy of it.
A \emph{setting} is one robot with one fault type.
Each recorded transition receives a disturbance that the model does not observe, $\sigma\tanh(g)$ with $g\sim\mathcal N(0,1)$ drawn afresh (\cref{sec:setting}).
The base model is the benchmark's predictor ($|W|=14{,}198{,}528$), trained with its released code and recipe, and its features are the image feature of a pretrained masked autoencoder ($d=768$)~\cite{he2022mae}.
Its readout returns two wrist angles on the hand, two cup coordinates on Ball-in-Cup and three end-effector coordinates on the arm.
The cross-entropy planner draws 256 candidates per round, keeps 32 and runs four rounds.
An attempt is two transitions of the benchmark's data-collection controller and three planned ones, with success threshold $\kappa=0.2$, and a run has $n_{\mathrm{att}}=100$ attempts (\cref{tab:notation} lists all values).
The benchmark's correction rule, residual reuse, adds the last readout residual to every prediction.

\paragraph{Faults.}
We hold the benchmark's disturbance fixed, so it no longer averages out but pushes on the command $a$ along a fixed actuator direction in every transition of a run, with level $g$ and proportional share $\lambda$,
\begin{equation}
  \sigma\tanh(g)\,\big[(1-\lambda) + \lambda\, a/a_{\mathrm{ref}}\big] ,
  \label{eq:fault}
\end{equation}
where $a_{\mathrm{ref}}$ is a reference command size.
The benchmark defines the same family~\cite{balestriero2026cwm}, which lets us reuse its fault settings.
Thus $\lambda=0$ gives a constant fault, $\lambda=1$ a proportional fault (for $g>0$, a motor that responds too strongly) and $\lambda=0.5$ a combined fault.
We test at $g_{\mathrm t}=\pm1.5$, a size of $0.905\,\sigma$ within the training range.
Each of the five settings has three trained base models.
The hand has a proportional, constant or combined fault, and Ball-in-Cup a proportional fault for which the benchmark has no published planning results.
The arm has a constant fault on its position command, where the benchmark has no proportional fault.

\paragraph{Packages and simulator.}
Fault packages are built at $g_{\mathrm b}=\pm1$, below the test level, so no package matches a test fault.
For each, we replay the commands of 6,553 recorded training episodes in the simulator and fine-tune a copy of the whole predictor for $n_{\mathrm{ft}}=3{,}000$ steps, which takes minutes (\cref{app:more}).
The simulator is deliberately imperfect: on the hand, for example, its nominal actuator response is 0.8 times the true one.
Fault packages are trained directly and $D_0$ on the change, and a setting's library holds $D_0$ and the two packages of its fault type, one per sign, so $K=3$.
We set $\beta=4$, $\pi=0.05$ and $q=99$, and calibrate $\Sigma$ and $\tau$ in the same simulator (\cref{app:details}).

\paragraph{Baselines and protocol.}
The strongest baseline, online fine-tuning, also keeps every transition seen and after each one takes five AdamW steps on a rank-8 low-rank adapter~\cite{hu2022lora} with our readout loss.
Its settings were chosen from grids of 108 and 72 runs on separate models at $g=\pm1.25$, and our design choices were likewise made on separate models of the first two settings (\cref{app:details}).
Each entry under a fault pools 600 attempts over three models and both signs, and counts success over whole runs, so slow adaptation is penalised.
An entry without a fault pools 300 attempts over three models.
Our reruns reproduce the benchmark's published planning results on the hand (5.0 and 12.3\% against 4 and 11\% for the base model and residual reuse)~\cite{balestriero2026cwm}.

\begin{table}[t]
  \centering
  \footnotesize
  \setlength{\tabcolsep}{3.5pt}
  \begin{tabular}{@{}llcc@{}}
    \toprule
    Symbol&Meaning&First&Maze\\
    \midrule
    $d$&feature size&768&--\\
    $|W|$&predictor weights&14,198,528&--\\
    $m$&readout coordinates&2,~2,~3&384\\
    $\kappa$&success threshold&0.2&0.5\\
    $g_{\mathrm b}$,~$g_{\mathrm t}$&fault level: build,~test&$\pm1$,~$\pm1.5$&--\\
    $n_{\mathrm{ft}}$&fine-tuning steps&3,000&--\\
    $K$&packages in a library&3~(2~or~5~in~some~tests)&2\\
    $\beta$&prior strength&4&--\\
    $\pi$&prior change probability&0.05&--\\
    $q$&flag percentile&99&--\\
    $n_{\mathrm{att}}$&attempts in a run&100&--\\
    $N$&probe set (\cref{sec:measure})&2,000&--\\
    \bottomrule
  \end{tabular}
  \caption{\textbf{Symbols and the values used} on the first benchmark (hand, Ball-in-Cup, arm) and on the maze (\cref{sec:maze}), whose readout is the visual features the planner scores and whose $\kappa$ is a distance to the goal.
  A dash means not used or not reported.}
  \label{tab:notation}
\end{table}

\begin{figure*}[t]
  \centering
  \includegraphics[width=\textwidth,height=1.35in,keepaspectratio]{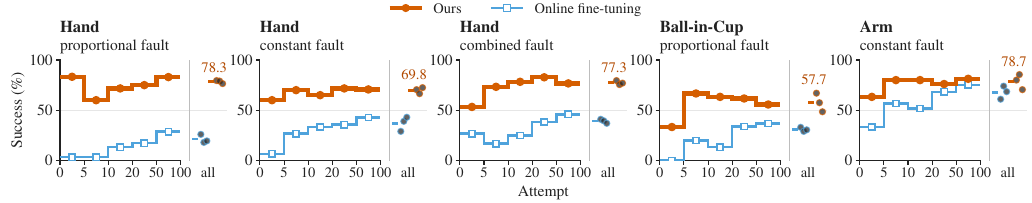}
  \caption{\textbf{What-If Weights (Ours) is above online fine-tuning on every setting and reaches its working level within five to ten attempts.}
  Success under a lasting fault by attempt window, drawn at equal width.
  Each point pools three models and both fault signs.
  The first two windows hold 30 attempts per setting (3.3 points each).
  Right of each panel: success over the whole run, pooled (tick, as in \cref{tab:main}) and per trained model (dots).}
  \label{fig:main}\label{fig:recovery}
\end{figure*}

\subsection{Main results}
\label{sec:results}
We first ask whether a few dials recover planning under a lasting fault, and how fast.
They do on every setting (\cref{tab:main,fig:main}): success is 0.0 to 2.8\% for the base model and 57.7 to 78.7\% for What-If Weights.
It beats online fine-tuning on each of the fifteen trained models, by at least 2.0 points (one arm model), since it estimates three dials over directions prepared offline rather than an adapter's many parameters.
Residual reuse helps most on the arm's constant fault (37.2\%), whereas under proportional faults it stays at or below the base model (1.2 and 1.5\%), as its authors predict.

Without a fault, What-If Weights reaches 49.3 to 91.7\% against 20.0 to 49.0\% for the base model, so the dials cost nothing when nothing is wrong.
Here the fault dials stay near zero and the level is set by the no-fault package, which alone at dial 1 reaches 48.7\% on the hand's proportional-fault models, against 25.3\%; under a fault, the matching fault package carries the prediction.
The dials can also be read: in the runs we tracked (\cref{app:details}), the matching dial settles at 1.06 to 1.21, close to 1.19, the size ratio between test fault and package.
The other two stay within 0.30 of zero.

The advantage lies in the number of attempts needed (\cref{fig:recovery}).
In the first five attempts our method succeeds in 53.3 to 83.3\% of attempts on four settings, and on Ball-in-Cup in 33.3\%, reaching 66.7\% in the next five.
Across the five settings, attempts 5 to 9 are at 60.0 to 80.0\% for What-If Weights and at 3.3 to 56.7\% for online fine-tuning.
Online fine-tuning starts at 0.0 to 33.3\% and peaks in attempts 50 to 99 on every setting, yet even there it remains well below ours on four of the five.
Compute per update is comparable: a median update takes 0.09 to 0.11\,s for our three dials, growing with their number, and 0.06 to 0.09\,s for online fine-tuning.

\subsection{When the fault changes or is not in the library}
\label{sec:changes}
A library is fixed before deployment, whereas a fault may change or be unanticipated (\cref{tab:changes}; combined faults are examined in \cref{sec:basis}).
When the fault switches sign at attempt 50, the change test empties the memory, and What-If Weights succeeds in 70.3\% of the remaining attempts.
Online fine-tuning, still fitted to the old fault, falls to 6.0\%.
When the fault is cleared, What-If Weights returns to 47.3\%, near its fault-free 49.3\%.
Too wide a library costs nothing measurable: adding the constant-fault pair to the proportional-fault library gives 78.2\% with five dials against 78.3\% with three.

Too narrow a library is a safety question: an unanticipated fault is then detected and reported rather than silently mishandled.
Without a proportional-fault package, the out-of-library flag fires in every attempt under a proportional fault (100\%), against at most 3\% for this library without a fault.
Correcting such a fault requires its package, so in a separate run with the flag not acting, success stays at the base model's 2.7\%.

\begin{table}[t]
  \centering
  \footnotesize
  \setlength{\tabcolsep}{5.0pt}
  \begin{tabular}{@{}lccc@{}}
    \toprule
    Robot, fault & \stackhead{Full\\dial fit} & \stackhead{Fit on\\features} & \stackhead{No\\memory} \\
    \midrule
    Hand, proportional & \textbf{54.7} & 30.2 & 35.7 \\
    Hand, constant     & \textbf{67.8} & 21.5 & 41.8 \\
    Hand, combined     & \textbf{63.0} & 35.2 & 35.8 \\
    Ball-in-Cup, proportional & \textbf{31.0} & 19.7 & 20.2 \\
    Arm, constant      & \textbf{84.8} & 28.5 & 47.3 \\
    \bottomrule
  \end{tabular}
  \caption{\textbf{Fitting on the readout and keeping a memory both matter.}
  Success (\%) with one part of the dial fit changed at a time, on a two-package library trained on the change.}
  \label{tab:components}
\end{table}

\subsection{Components and simulator quality}
\label{sec:components}
We next ask which parts of the dial fit matter and how accurate the simulator must be.
Fitting the dials on all 768 feature coordinates instead of the readout lowers success on every setting (\cref{tab:components}).
This comparison uses a two-package library trained on the change, without the no-fault package, so its full-fit column differs from \cref{tab:main}.
The drop is sharpest on the constant fault of the hand (67.8 to 21.5\%) and of the arm (84.8 to 28.5\%).
Resetting the dials at each attempt lowers it on every setting too.

Performance degrades gradually with simulator error, as tested on separate models of the hand's proportional fault with two fault packages.
A library trained on the change reaches 66.0\% in the exact simulator, and in our imperfect one 53.5\%, against 70.5\% trained directly.
Simulators that hold each command for three of four steps or mix the command axes by 10 degrees still give 35.0 to 47.8\% across the two recipes, above online fine-tuning's 23.5\%.
Only severe errors, holding for two of four steps or mixing by 60 degrees, break the method, at 20.0\% or less on the one model tested.

\subsection{A second public benchmark}
\label{sec:maze}

\begin{table}[t]
  \centering
  \footnotesize
  \setlength{\tabcolsep}{4.5pt}
  \begin{tabular}{@{}lccc@{}}
    \toprule
    Fault on the maze & Base & Best published & Ours \\
    \midrule
    Heavier ball ($\times$10) & 36.0 & 42.8 & \textbf{63.2} \\
    More damping ($\times$50) & 47.2 & 63.6 & \textbf{78.4} \\
    Damping $\times$50 + ball $\times$5 & 42.4 & 52.8 & \textbf{75.2} \\
    Damping $\times$20 + ball $\times$2 & 68.8 & 77.6 & \textbf{85.2} \\
    Damping $\times$30 + ball $\times$3 & 56.0 & 68.0 & \textbf{83.6} \\
    \midrule
    Mean of the five faults & 50.1 & 61.0 & \textbf{77.1} \\
    No fault & 84.4 & -- & \textbf{88.4} \\
    \bottomrule
  \end{tabular}
  \caption{\textbf{On a released model from a second public benchmark, two packages are above the published online adaptation methods we reran on all five faults, three of them combined.}
  Success (\%) on the maze, mean of five seeds with 50 episodes each.
  Base is the base model, here the released one.
  Best published is, per fault, the best of our reruns of AdaJEPA (adapting the last or the first predictor layers)~\cite{wang2026adajepa} and Sandwich-Residuals~\cite{soni2026sandwich}.
  Ours (What-If Weights) has packages only for more damping ($\times$50) and a heavier ball ($\times$10) (seed standard deviation 3.6 to 8.2).
  ``Ball $\times k$'' scales the ball's mass and ``damping $\times k$'' the joint damping by $k$.}
  \label{tab:maze}
\end{table}

A second benchmark tests generality, with a different robot, a model released by others that we adapt post hoc, and faults in the physics rather than the actuator.
In this maze from the test-time adaptation literature~\cite{wang2026adajepa,soni2026sandwich}, two motors push a ball.
A world model trained on images~\cite{wang2026straightening} predicts the next features from recent frames, the ball's position and velocity, and the motor forces.
Its faults make the ball heavier, damp the joints more, or both.
The planner replans up to 20 times per episode, and an episode succeeds if the ball ends within 0.5 of the goal.
We use the released checkpoint and the evaluation protocol of~\cite{soni2026sandwich}.
The library holds two single-fault packages, for more damping ($\times$50) and a heavier ball ($\times$10), trained on the change in a simulator whose motors are 0.7 times as strong as the benchmark's.
There is no no-fault package, because the maze's recorded data carry no random disturbance to average out.
Here the planner scores 384 visual features rather than a handful of coordinates; the principle is the same, namely to fit the dials where the planner scores.
The dials are thus fitted on these features, within each episode and without memory across episodes.

What-If Weights is above the best of the published online adaptation methods we reran on all five faults, in mean over five seeds, by 7.6 to 22.4 points, and it keeps the fault-free level (88.4 against 84.4\%, \cref{tab:maze}).
Three of the five are combined faults with no package of their own, yet the two single-fault packages cover them at 75.2, 85.2 and 83.6\%, level with or above packages built for each (74.0, 84.4 and 81.2\%).
Two design choices depend on the setting, namely memory across episodes and the package recipe, so on the maze each is selected on one held-out seed never used for scoring.
In this screen, memory lowered success with directly trained packages (51.0 against 61.0\%, mean of two faults), unlike on the first benchmark.
As for the recipe, training on the change is better on the heavier ball (63.2 against 48.8\%) and on the arm (89.5 against 78.7\%).
In contrast, training directly is better on the other four settings of the first benchmark, and by 1.6 to 3.2 points on the maze's damping faults.

\subsection{What the packages look like}
\label{sec:measure}
We measure this count on the hand's combined-fault setting with three trained models, $N=2{,}000$ recorded fault-free transitions and nine packages (no fault, constant $\pm$, proportional $\pm$, combined $\pm$ from two recipes).
First, as weight vectors the packages look unrelated: every pair of the seven packages of \cref{fig:geometry} has cosine 0.12 to 0.25 in the two models measured (\cref{fig:geometry}a).
Second, in the readout they occupy only two to three directions: the nine effects hold 90 to 91\% of their energy (total squared norm) in two directions and 97\% in three (\cref{fig:geometry}c).
The effects are vectors in $\R^{Nm}$ with $Nm=4{,}000$, so this is not forced by $m=2$.
In contrast, three directions hold 69\% of the feature effects and 56 to 57\% of the weights, so the readout discards most of what distinguishes the packages as weights.
Third, opposite faults are nearly but not exactly opposite.
Their effects are anti-aligned (\cref{fig:geometry}b): $-0.73$ to $-0.80$ for the constant, $-0.56$ to $-0.67$ for the proportional and $-0.80$ to $-0.84$ for the combined fault.
Yet a multiple of the constant $+$ effect leaves 36 to 47\% of the constant $-$ effect's energy, so each sign needs its own package (see also \cref{app:ident}).

\Cref{prop:reach} also tells when single-fault packages can stand in for a combined fault.
As a proxy target we take the combined-fault package's effect at dial 1 on the recorded fault-free transitions.
Its least-squares residual on the five-package library of no-fault, constant and proportional packages is 3.1 to 5.3\% of its energy in readout coordinates, against 73 to 81\% in feature coordinates (\cref{app:more}).
The single-fault packages thus reproduce most of the combined package's predictions on recorded transitions, which a weight-space analysis would not suggest.

\subsection{Does the structure transfer to planning?}
\label{sec:basis}
On our second benchmark, a maze, two single-fault packages cover three combined faults as well as packages built for each of them (\cref{sec:maze}).
On the hand, single-fault packages recover part of the combined fault (\cref{tab:changes}): the five-package library with online dials reaches 47.5\%, against 77.3\% with packages built on that fault.
This is above online fine-tuning at 39.2\% (by only 1.0 point on one model) and far above the base model.
Building a package for an anticipated combined fault is thus the reliable choice.

Two diagnostics indicate that the dial fit is not the cause of the gap: dials held fixed at the simulator's best fit reach 36.8\%, and the fault packages re-expressed as their three leading readout directions reach 41.8\% (\cref{tab:changes}, \cref{app:more}).

A likely explanation is that the check above is narrow: it uses recorded fault-free transitions at the fault size the packages were built at, whereas the planner scores its own commands under a larger test fault.
Moreover, the maze combines two separate physical parameters, ball mass and joint damping, within the sizes the packages were built for, whereas the hand's mix couples a constant and a proportional push on one actuator.
The low-dimensional structure thus helps explain why a few dials suffice for anticipated faults, and it motivates libraries trained jointly over combined faults to span a fault family.

\section{Related work}
\label{sec:related}

\paragraph{Test-time adaptation of world models.}
The closest line adapts a latent world model during deployment by gradient steps on the robot's transitions: AdaJEPA updates its last layers inside the planning loop~\cite{wang2026adajepa}, and Sandwich-Residuals trains small modules around a frozen predictor~\cite{soni2026sandwich}.
JEPA-TTT keeps training across episodes~\cite{zhang2026jepattt}, and few-shot residual adaptation learns corrections from three episodes~\cite{suliga2026fewshot}.
OpTTA adds an optimistic term because prediction error alone does not serve planning~\cite{mete2026optta}, a form of the objective mismatch known in model-based reinforcement learning~\cite{lambert2020objective}.
Like test-time training in vision~\cite{sun2020ttt}, they estimate many parameters from few transitions.
We share their setting but estimate a few dials over directions prepared offline, and we compare with AdaJEPA and Sandwich-Residuals on the maze (\cref{sec:maze}).
Library of Hands keeps the model frozen and infers a map on the commands, with a library and an evidence-based change test~\cite{ahmad2026hands}.
It assumes a command-side mismatch, whereas our dials change the weights; the two views are complementary.

\paragraph{Weight differences as directions.}
Task arithmetic edits a model by adding fine-tuning differences~\cite{ilharco2023task}.
For neural solvers of partial differential equations, the difference between experts at two values of a physical parameter defines a direction to other values~\cite{wang2026directions}.
We keep the weight difference as a direction, but ours come from a fault simulator, with coefficients inferred online.
We count them where the task is scored, not in weight space, as low-rank adapters~\cite{hu2022lora} and intrinsic-dimension analyses~\cite{aghajanyan2021intrinsic} do.

\paragraph{System identification and conditioned models.}
The classical answer to changed dynamics trains across randomised simulators~\cite{tobin2017domain} or conditions a policy or model on physical parameters inferred online~\cite{yu2017preparing,kumar2021rma,roder2025dali}.
Simulator-trained world models have also been calibrated to a target domain with latent residuals fitted on offline target data~\cite{lanier2025redraw}.
Meta-learned dynamics models adapt online from recent transitions~\cite{nagabandi2019learning}.
Behaviour repertoires built in simulation let a damaged robot recover within a few trials~\cite{cully2015robots}.
These build the adaptation into training, need target data, or act on the policy.
What-If Weights is added to an already trained model and uses only the transitions seen while acting.

\paragraph{Weights written from a description.}
A recent line writes network weights without gradient training.
Language-model agents can write edits of JEPA world models from a text description of a physical change, including a closed-form edit for a change of action scale~\cite{kocabay2026wsp}.
Other work writes whole networks from physical laws~\cite{sato2026physics2weight} or known rules~\cite{lehmann2026compiling}.
We share with~\cite{kocabay2026wsp} the aim of changing a trained world model in weight space without data from the changed world.
There, however, the amount of change is given as input, whereas our packages come from a simulator and their amounts are estimated online.

\section{Scope and outlook}
\label{sec:limits}
What-If Weights is designed for fault families that can be anticipated and simulated.
A fault type without a package is not corrected (2.7\%), however it is detected and reported in 100\% of attempts.
Our evaluation is in simulation: the first benchmark's faults act on the actuator with three trained models per setting, and the maze has one released model.
These boundaries point to a natural next step, namely training the packages of a library jointly over combined faults, so that a small and reusable library spans a whole fault family and can accompany a trained world model.
Faults beyond the actuator on the first benchmark's robots and a physical robot are further steps.

\section{Conclusion}
\label{sec:conclusion}
A world model frozen at the physics of its training data fails repeatedly once that physics changes, because its predictions then err in the same direction at every step.
Our What-If Weights prepares the model for such changes before deployment instead of retraining it after they occur.
A rough simulator turns each anticipated fault into a what-if package, and on the robot the model adapts by inferring a few dials that set how much of each package applies.
A measurement helps explain why so few dials suffice: in the few coordinates the planner scores, packages that look unrelated as weights occupy only two to three directions.
Adapting a model with fourteen million weights thus reduces to estimating two to five numbers, with no model fine-tuning required on the robot.
On five settings of our first benchmark, this raised planning success under lasting faults from at most 2.8\% to 57.7--78.7\% over the whole run, a level reached within five to ten attempts, and exceeded tuned online fine-tuning on each of fifteen trained models.
On a second benchmark, applied to a model released by others, it exceeded the best of the published online adaptation methods we reran on all five faults.
The dials also followed a fault that reversed (70.3\% against 6.0\% for online fine-tuning) and flagged a fault type the library did not cover.
The method is bounded by what was anticipated and simulated: a fault type without a package is detected rather than corrected, and single-fault packages cover combined faults as well as dedicated packages on the maze but only partly on the hand.
Within these bounds, and in the simulated settings we tested, the results show that a world model need not relearn its physics through repeated failure.
It can carry prepared responses to anticipated faults and infer, from the transitions it observes, how much of each applies.

{
    \small
    \bibliographystyle{ieeenat_fullname}
    \bibliography{refs}
}

\clearpage
\appendix
\section{Proof of \cref{prop:reach}}
\label{app:proof}

\begin{proof}
By \cref{eq:crosstalk,eq:error}, $e(W(c))-t_\theta=\big(\sum_i c_i e_i-t_\theta\big)+R(c)$ for every $c$.
At $c^\star$ the triangle inequality gives the first claim.
A least-squares $c^\star$ exists because $\spn\{e_i\}$ is a finite-dimensional, hence closed, subspace of $\R^{Nm}$.
At such a $c^\star$ the first norm equals $\dist(t_\theta,\spn\{e_i\})$.
The infimum is at most the value at $c^\star$.
For the converse, the reverse triangle inequality gives $E_\theta(W(c))\ge\|\sum_i c_i e_i-t_\theta\|-\|R(c)\|$.
The first norm is at least the distance to the span.
\end{proof}

\paragraph{Size of the cross-talk.}
The cross-talk vanishes if $e$ is affine in $W$.
If $e$ is twice differentiable, first-order terms cancel in \cref{eq:crosstalk}, so for bounded dials $R(c)$ is second order in the package size.
It collects interaction between packages and curvature along each.

\paragraph{Worst case over a fault family.}
For a fault family $\Theta$, the worst case of the first term is $\sup_{\theta\in\Theta}\dist(t_\theta,\spn\{e_i\})$.
No library of $K$ packages makes it smaller than the Kolmogorov $K$-width $\inf_{\dim V\le K}\sup_{\theta\in\Theta}\dist(t_\theta,V)$ of the targets~\cite{pinkus1985nwidths}, since $\spn\{e_i\}$ is one such subspace $V$ of $\R^{Nm}$.
Where cross-talk is small over the dials considered, the two bounds of \cref{prop:reach} pin the best achievable error to this distance.

\section{Energy share and conditioning of the dial fit}
\label{app:ident}

\paragraph{Energy share.}
The true faults' targets are not observed offline, so as a proxy we measure the dimension of a set of packages' own effects.
The measure is the energy share $\eta_k=\sum_{r\le k}\gamma_r/\sum_r\gamma_r$ of the eigenvalues $\gamma_1\ge\dots\ge\gamma_K$ of their uncentred Gram matrix $G_{ij}=\langle e_i,e_j\rangle$, and likewise for the $D_i$ and for feature-space effects.
Since $\sum_r\gamma_r=\sum_i\|e_i\|^2$, $\eta_k$ is the share of the effects' total squared norm captured by the best $k$-dimensional subspace, spanned by their $k$ leading directions.

\paragraph{Conditioning of the dial fit.}
The same matrix $G$ governs how well the transitions in memory separate the dials.

\begin{remark}[Identifiability of the dials]
\label{rem:ident}
Nearly opposite packages have dials that are hard to tell apart.
Let $A_s\in\R^{m\times K}$ be the Jacobian of $h(f_{W(c)}(z_s,a_s))$ with respect to $c$.
The Gauss--Newton approximation of the Hessian of the objective in \cref{eq:map} is the prior precision $P_0=\beta I$ plus what the data add,
\begin{equation}
  \Lambda(c)=P_0+\tfrac1\tau\textstyle\sum_{s\in\mathcal M}A_s^{\top}\Sigma^{-1}A_s .
  \label{eq:precision}
\end{equation}
In that approximation it is the precision of the dials' Laplace-approximate posterior.
At $c=0$, column $i$ of $S^{-1}A_s$ is the derivative of the scaled readout prediction along package $i$, and $e_i$ stacks its unit-step finite differences over the probe set.
So if the memory resembles the probe set, the data term is close to a multiple of $G$ to first order (recall $\Sigma^{-1}=S^{-2}/v$).
Take packages $i$ and $j$ whose effects have equal norm $\alpha$ and cosine $\rho$.
The $2\times2$ block of $G$ has eigenvalues $\alpha^2(1+\rho)$ along the dial direction $c_i+c_j$ and $\alpha^2(1-\rho)$ along $c_i-c_j$.
Let $\rho=-0.8$, close to what we measure between a constant or combined fault and its opposite.
With the other dials held fixed, the data constrain $c_i+c_j$ nine times less than $c_i-c_j$, while the isotropic prior adds the same precision to both.

One can re-express the library as $D'_r=s_r\sum_i V_{ir}D_i$.
Here $V_{\cdot r}$ is the unit eigenvector of $G$ for $\gamma_r>0$, $s_r=\bar\alpha/\sqrt{\gamma_r}$, and $\bar\alpha$ is the root-mean-square norm of the $e_i$.
This makes the effect combinations $s_r\sum_i V_{ir}e_i$ orthogonal with equal norm $\bar\alpha$.
The new packages' effects equal these combinations up to cross-talk.
However, scaling a weak direction up to that norm can leave the linear regime.
In our test the actual effect departed from its linearisation by 25 to 40\% of its energy for the first two directions and more than 100\% for the third.
The remark thus concerns the conditioning of the dial fit; \cref{sec:basis} reports how the re-expressed library plans.
\end{remark}

\section{Implementation and protocol details}
\label{app:details}
This appendix gives the details of the dial fit, the change test and the out-of-library flag on the first benchmark, and the protocol by which the method and its baselines were fixed.

\paragraph{Dial fit.}
The dial fit is a maximum a posteriori estimate over the transitions in memory, as in moving-horizon estimation~\cite{rao2003mhe}.
Its prior is the base model, with precision $P_0=\beta I=4I$.
The noise covariance is $\Sigma=v\,S^2$, and both $v$ and the temperature $\tau$ come from replays in the same imperfect simulator that builds the packages.
Here $v$ is the base model's mean squared scaled residual on fault-free replays.
The temperature is the smallest grid value whose 90\% intervals cover the simulator's best-fitting dials for at least 90\% of event--dial pairs, over simulated events at $g=0$ and $\pm1.25$.
In words, $\tau$ makes the fit's uncertainty as small as possible while its 90\% intervals still contain the best-fitting dials at least 90\% of the time.
With at most five unknowns the problem is tiny.
At most ten damped Gauss--Newton (Levenberg--Marquardt) steps from the last estimate solve it.

\paragraph{Change test.}
At the first transition of each attempt, the change test compares the transition's linearised marginal likelihood under the carried posterior and under the prior, as in Bayesian change-point detection~\cite{adams2007bocpd}.
The prior change probability is $\pi=0.05$.
If a change is more likely than not, the memory is emptied.

\paragraph{Out-of-library flag.}
The flag's statistic is the attempt's mean whitened squared residual at the fitted dials.
The flag fires if this statistic exceeds the $q$-th percentile of fault-free simulator replays, with $q=99$.
The method then reports this and plans the rest of the attempt with the base model, all dials at zero.

\paragraph{Success criterion.}
An attempt on the first benchmark succeeds if the true coordinates' root-mean-square standardised distance to the goal ends below $\kappa=0.2$.

\paragraph{Selection protocol.}
Design choices were made on separate models of the first two settings.
The final recipe was adopted by a rule written before its confirmation runs on the reported models of those two settings.
The final method was run on the other three settings only after it was fixed, with success thresholds fixed before the runs.
The combined-fault models had also served in earlier exploratory runs with different libraries; the reported runs use the fixed method.
The success per attempt window (\cref{fig:recovery}) and the median update times were read from the same runs after they finished.
The dial values in \cref{sec:results} were recorded on the hand's proportional fault for both signs, and on the positive sign of the other settings except the hand's constant fault.
On the maze, the two binary choices, memory across episodes and the package recipe, were each made on one held-out seed never used for scoring.
The memory screen there used directly trained packages.

\paragraph{Details of \cref{tab:changes,tab:components}.}
In \cref{tab:changes}, the two rows with a changing fault use the change test and report attempts 50 to 99.
The two rows on library width and the three rows with single-fault packages use libraries calibrated on fault-free replays only, with the main library's temperature, and the row with packages built on the combined fault repeats \cref{tab:main}.
The entry marked $^{\dagger}$ is measured with the out-of-library flag not acting; in a separate run the flag fires in 100\% of these attempts, against at most 5\% with the matching library.
In both tables, Fine-tuning is online fine-tuning, Base is the base model and bold marks the best in each row.
In \cref{tab:components}, the fit on features uses all 768 feature coordinates instead of the readout, and the two-package library, trained on the change, is held fixed.

\section{Additional measurements}
\label{app:more}
\paragraph{Cost of a package.}
Rendering dominates the cost: for one hand package, rendering and encoding took 620.5\,s and fine-tuning 41.8\,s.

\paragraph{Reproduction on the arm.}
On the arm our fault-free base model reaches 49.0\% against the published 65\%, so there we only compare methods, which share predictors, readouts, goals and faults.

\paragraph{Readout effects within one sign.}
Within one sign, constant and proportional effects are nearly independent ($|\!\cos|\le0.33$), and the combined package aligns with the constant one (0.90 to 0.92 for the positive sign, 0.81 to 0.84 for the negative).

\paragraph{Single-fault packages against the combined-fault package.}
For the proxy target of \cref{sec:measure}, the combined-fault package's effect at dial 1 on the recorded fault-free transitions, the following holds.
In weight space the projection leaves 94 to 96\% of its norm.
Cross-talk at the least-squares dials is 4.1 to 13.8\% of the target's energy, and the summed weights miss the target by 4.9 to 19.6\% of its energy, more on the negative sign.

\paragraph{Diagnostics for the combined fault on the hand.}
Two diagnostics argue against the dial fit as the cause of the gap.
Dials held fixed at the simulator's best fit do worse, at 36.8\%.
Re-expressing the four fault packages as their three leading readout directions (\cref{app:ident}), a count fixed by a 95\% energy rule (they hold 99\%), gives 41.8\%, and all four directions give 50.0\%.
Without a fault, this three-direction library reaches 68.7\%, against 25.0\% for the base model.
The gap is larger under the negative test fault (23.0 to 36.7\% for the libraries with online dials against 72.0\% for the combined-fault package) than under the positive one (58.7 to 63.3\% against 82.7\%).

\paragraph{Cost of a dial update on the maze.}
A dial update takes 0.42 to 0.54\,s, against 2.31 to 2.70\,s of planning per replan.

\end{document}